\documentclass[letterpaper,10pt,conference]{ieeeconf}
\usepackage[T1]{fontenc}
\IEEEoverridecommandlockouts
\usepackage{mathptmx}
\usepackage{etoolbox}
\usepackage{amsmath,amssymb,graphicx,booktabs,url}
\usepackage{microtype}
\usepackage[hidelinks]{hyperref}
\makeatletter
\patchcmd{\abstract}{\textit{Abstract}}{\textrm{Abstract}}{}{}
\patchcmd{\abstract}{\textbf{Abstract}}{\textrm{Abstract}}{}{}
\patchcmd{\abstract}{\@IEEEabskeysecsize\bfseries}{\@IEEEabskeysecsize\normalfont}{}{}
\patchcmd{\section}{\scshape}{\upshape}{}{}
\patchcmd{\subsection}{\itshape}{\upshape}{}{}
\patchcmd{\@makecaption}{\scshape}{\upshape}{}{}
\let\@IEEEappendixsavesection\section
\def\fnum@table{Table \thetable}
\makeatother
\graphicspath{{figures/}}
\title{Ensemble World Models for Multi-Agent Reinforcement Learning in Cooperative Robotics}
\newif\ifanonymous
\anonymousfalse
\ifanonymous
\author{Anonymous authors}
\hypersetup{pdftitle={World-model residual guidance for cooperative humanoid transport},pdfauthor={}}
\else
\author{Mubai Ding$^{1}$, Yisen Li$^{2}$, Nuo Lei$^{3}$, and Hao Zhang$^{4}$%
\thanks{$^{1}$Fudan University, Shanghai, China.}%
\thanks{$^{2}$University of Pennsylvania, Philadelphia, PA, USA.}%
\thanks{$^{3}$National University of Singapore, Singapore.}%
\thanks{$^{4}$Carnegie Mellon University, Pittsburgh, PA, USA.}%
}
\hypersetup{pdftitle={World-model residual guidance for cooperative humanoid transport},pdfauthor={Mubai Ding, Yisen Li, Nuo Lei, Hao E. Zhang}}
\fi
\begin{document}
\maketitle

\begin{abstract}
Cooperative humanoid transport requires robots to move a shared load while maintaining balance and support, yet each robot's motion is altered by its partners and the controller executing its commands, making coordinated policy improvement difficult. Differentiable world models can anticipate these coupled effects, but agreement between model and critic gradients for the team can conceal disagreement for an individual robot, leaving conflicting learning signals unresolved. To address this problem, we propose world-model residual guidance (WMRG), which learns corrections to existing control commands using short predictions of the team's response. The method augments an actor objective based on environment interactions with a model-minus-critic return correction, checks gradient agreement separately for each robot, and weights the correction by directional consistency and prediction uncertainty. Our analysis characterizes why team-level agreement is insufficient, derives the full gradient of the model correction, and separates state selection from uniform gradient scaling. In simulated cooperative transport under equal environment interaction budgets, the ungated variant improves mean return by approximately $11\%$ over soft actor--critic with stochastic value gradients using the same model architecture, while using $75\%$ fewer predicted transitions across ensemble members. At matched mean guidance weights, per-robot filtering changes the correction direction, showing that state selection shapes policy updates beyond uniform gradient scaling.
\end{abstract}

\section{Introduction}

Humanoid teams can share loads that are difficult for one robot to handle, but each robot's motion changes the support and clearance available to its partners, making payload transport a coupled control problem. In a confined passage, the team must coordinate speed and heading, while maintaining balance and contact through the turn. Hierarchical human--humanoid systems connect task interpretation to learned coordination, then realize those decisions through whole-body control, making the execution interface central to collaborative transport~\cite{zhang2026cognition}.

A hierarchical controller separates task commands from motion execution, with a safety filter enforcing state-dependent constraints, as formalized through control barrier functions~\cite{cbf}. Residual reinforcement learning adjusts the command delivered to an existing controller, retaining the underlying controller, while adapting task decisions~\cite{residual2019}. With centralized training, a joint critic evaluates local actions, while execution can retain local sensing~\cite{maddpg}. To guide these actions with a model, prediction must follow command transformation through the execution hierarchy, including the physical response of the coupled team.

Probabilistic policy search propagates uncertainty through learned Gaussian-process dynamics, evaluates policies by approximate inference, and obtains analytic gradients of the long-term objective~\cite{pilco2011}. Stochastic value gradients differentiate return through learned dynamics, propagate its dependence on actions, and use those derivatives for policy improvement~\cite{svg}. Short model rollouts can terminate in a learned critic, combining near-term dynamics with an estimate of subsequent return, to limit reliance on long-range predictions~\cite{maac}. However, accurate average predictions need not provide useful action derivatives, since policy improvement depends on how errors affect the return gradient~\cite{mage}. Since the critic learns from executed transitions, its action derivatives provide an interaction-based reference, allowing model guidance to be assessed within the same execution hierarchy.

For a coupled team, joint gradient agreement adds contributions from all robots, so a positive contribution can conceal an opposed direction for another robot. Agreement among model predictions also differs from agreement with the interaction-trained critic, because models can share the same directional bias, even when prediction error is small. To this end, we propose world-model residual guidance (WMRG), which supplements an interaction-based actor objective with a weighted difference between short model return and critic value. A joint ensemble predicts the response through the fixed execution hierarchy, allowing comparisons within each robot's action block to determine one shared correction weight, while deployment retains local observations.

The contributions are summarized as follows: (1) WMRG combines short predictions of coupled robot motion with residual policy learning, using the existing controller hierarchy as the modeled execution interface, while deployment retains local policies and existing controllers. (2) A robot-wise agreement characterization explains why joint consistency can conceal local conflict, the gradient derivation separates current-action and later-policy contributions, and a matched-mean decomposition identifies how state selection changes the correction direction. (3) Equal-budget transport comparisons demonstrate approximately $11\%$ higher mean return with $75\%$ fewer predicted transitions than a stochastic-value-gradient baseline using the same model architecture, directional diagnostics isolate the effect of state selection, and paired trajectories connect learned corrections to payload support.

\begin{figure*}[!t]
\centering
\includegraphics[width=\textwidth]{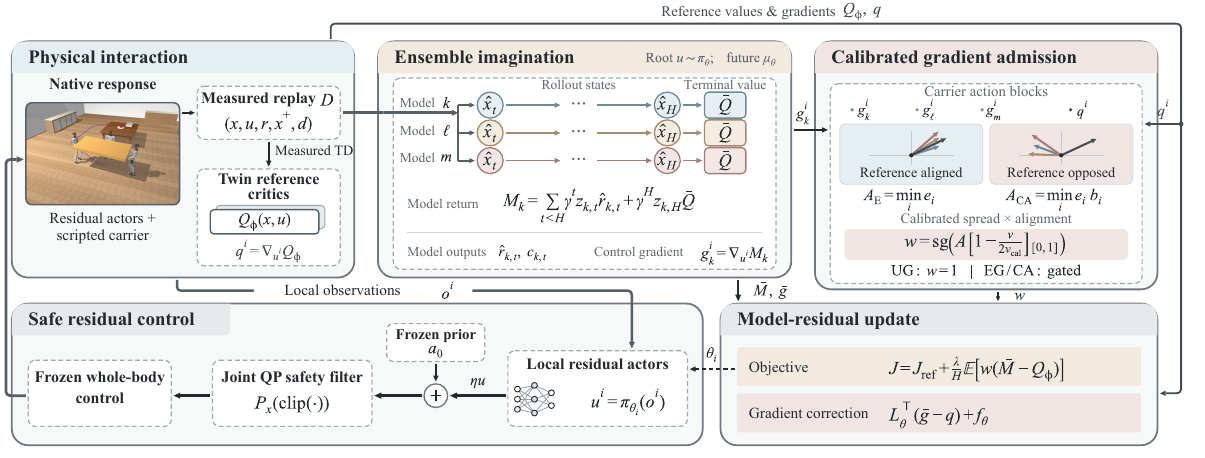}
\caption{WMRG predicts joint motion from interaction data, checks gradients for each robot, and weights a return correction during training. Ungated (UG) guidance retains it fully, ensemble-gated (EG) guidance checks model agreement, and critic-anchored (CA) guidance adds the critic comparison.}
\label{fig:method}
\end{figure*}

\section{Related work}

\subsection{Cooperative control and residual learning}
Distributed predictive control treats connected legged robots as a coupled system, shares planning across agents, and preserves interaction constraints~\cite{fawcett2023}. For mechanically independent robots, decentralized pinch--lift--move policies coordinate contact through payload-relative rewards, demonstrating learned cooperation without a rigid inter-robot connection~\cite{decplm}. Interaction-oriented whole-body control learns responses to load disturbances, separates upper-body interaction from lower-body support, and executes compliant transport using proprioceptive histories~\cite{zhang2026interaction}. Learned force control coordinates a legged base and manipulator, regulates interaction without dedicated force measurements, and adjusts whole-body motion to the desired contact force~\cite{portela2024}. Residual dynamics learning combines an approximate transition model with a learned correction, estimates the discrepancy from observed transitions, and uses the corrected model for policy search~\cite{saveriano2017}. Model residuals change predicted transitions, whereas command residuals change actions, making the execution interface central to how predictions guide learning.

For heterogeneous teams, quadratic gradient projections enforce Lyapunov contraction, reducing the mismatch between decentralized updates and cooperative optimization~\cite{zhang2026learning}. Safety-aligned gradient enforcement distinguishes proposed actions from their filtered execution, aligns policy learning with this safety transformation, and regulates the resulting team updates~\cite{li2026sage}. These methods address execution and adaptation, while WMRG asks when predicted dynamics should modify a residual policy update, using a joint model above the fixed controller hierarchy.

\subsection{World models for policy improvement}
Soft actor--critic (SAC) learns from replayed interactions, balances return with policy entropy, and supports off-policy actor updates~\cite{sac}. Its extension with stochastic value gradients (SAC--SVG) uses short predictions for policy improvement, retains critic learning from interactions, and provides a direct comparison for model guidance~\cite{sacsvg}. Short synthetic branches also support model-based policy optimization, extending replay data near observed states, while controlling reliance on model rollouts~\cite{mbpo}. Probabilistic neural ensembles represent transition noise and model uncertainty separately, propagate both through sampled trajectories, and evaluate candidate action sequences within a receding-horizon planner~\cite{pets2018}.

Latent world models instead support imagined behavior learning, learning a policy within predicted trajectories, as demonstrated by Dreamer~\cite{dreamer}. At the whole-body level, SuperMimic learns humanoid tracking through a differentiable world model, extending model-guided policy learning to motion execution~\cite{supermimic}. WMRG retains the interaction-based objective, adds a model-minus-critic correction, and selects its contribution through robot-wise gradient comparisons.

\subsection{Selecting useful model gradients}
Prediction accuracy concerns estimated outcomes, whereas policy improvement uses their sensitivity to actions, making directional consistency a separate criterion for selecting model guidance. Value-aware model learning measures predictive error through its effect on value estimates, coupling model fitting to the downstream objective, instead of treating every state error equally~\cite{vaml}. Ensemble value expansion combines predictions across horizons, accounting for uncertainty in the resulting targets, to improve critic learning~\cite{steve}. Gradient-direction resampling weights transitions by agreement among critic derivatives, using directional consistency to guide policy learning, beyond their scalar value estimates~\cite{vmfer}. Gradient surgery detects conflicts through task-gradient inner products, projects the conflicting components before combining updates, and changes how shared parameters serve multiple objectives~\cite{pcgrad2020}.

For physically coupled robots, WMRG compares model and critic directions within each robot's action block, then isolates the effect of state selection with matched-mean controls.

\section{Methodology}
\label{sec:method}

\subsection{Problem formulation}
Consider a team carrying a shared payload, in which $m$ robots learn to adjust their motion, while any additional robots follow fixed policies.
For learning robot $i\in\{1,\ldots,m\}$, the local observation $o_t^i$ contains current measurements and history features, from which the policy $\pi_{\theta_i}(\cdot\mid o_t^i)$ samples a residual command $u_t^i$.
The policy has parameters $\theta_i$, and its residual command has $d_u$ components, bounded by $\lVert u_t^i\rVert_\infty\leq1$.
With the joint observation written as $x_t=(o_t^1,\ldots,o_t^m)$ and the joint residual as $u_t=(u_t^1,\ldots,u_t^m)$, a fixed nominal controller $a_0$ provides the base command, which is combined with the residual and passed through the fixed state-dependent safety filter $P_{x_t}$:
\begin{equation}
 a_t=P_{x_t}\!\left(\operatorname{clip}\!\left(a_0(x_t)+\rho u_t,-1,1\right)\right).
 \label{eq:execution}
\end{equation}
After scaling the residual by $\rho>0$, clipping acts elementwise on the combined nominal and residual command, with the filtered target $a_t$ tracked by a fixed whole-body controller.
At each interaction step $t$, the transition $(x_t,u_t,r_t,x_{t+1},d_t)$ is stored in the replay buffer $D$, where $r_t$ is the shared reward and $d_t$ indicates task termination.

Conditioning on the proposed $u_t$, the world model predicts the combined effect of filtering, tracking, and physical interaction through the controller hierarchy.
During training, joint observations support the adaptation of residual policies with parameters $\theta=(\theta_1,\ldots,\theta_m)$, while execution retains local observations and the existing controllers.

\subsection{Short predictions for policy improvement}
WMRG predicts a short continuation, compares it with the critic's estimate, and corrects the reference actor objective.
Let $p_D$ denote the observation distribution induced by replay buffer $D$ and $\pi_\theta(u\mid x)=\prod_i\pi_{\theta_i}(u^i\mid o^i)$ the joint policy, whose value is learned from replayed transitions by two centralized critics $Q_{\phi_j}$, with parameters $\phi_j$ for $j\in\{1,2\}$.
Using $Q_\phi=\min_jQ_{\phi_j}$ and its target-network counterpart $\bar Q$, with discount $0\leq\gamma<1$ and entropy temperature $\alpha\geq0$, the temporal-difference target is
\begin{equation}
 \begin{aligned}
 y_t={}&r_t+\gamma(1-d_t)\bigl\{\bar Q(x_{t+1},u')\\
 &\hspace{30mm}-\alpha\log\pi_\theta(u'\mid x_{t+1})\bigr\}.
 \end{aligned}
 \label{eq:critic}
\end{equation}
With $u'\sim\pi_\theta(\cdot\mid x_{t+1})$, the target suppresses continuation at physical failure or goal completion through $d_t=1$, while retaining it at time-limit truncation.
Writing $\operatorname{E}$ for expectation, we maximize the reference actor objective formed from the SAC value and entropy terms, with coefficient $\beta\geq0$ penalizing large residuals:
\begin{equation}
 J_{\mathrm{ref}}=\operatorname{E}_{p_D,\pi_\theta}
 \bigl\{Q_\phi(x,u)-\alpha\log\pi_\theta(u\mid x)-\beta\lVert u\rVert_2^2\bigr\}.
 \label{eq:reference}
\end{equation}

An ensemble of $K$ independently trained models predicts the joint response, with next-observation, reward, and continuation predictions denoted by $\hat f_k$, $\hat r_k$, and $c_k$ for $k\in\{1,\ldots,K\}$.
On independently sampled replay data, each member combines normalized squared errors for observation increments and rewards with cross-entropy for termination, matching the three predicted quantities.
Starting from $\hat x_{k,0}=x$ and $\hat u_{k,0}=u$, the rollout follows $\hat x_{k,t+1}=\hat f_k(\hat x_{k,t},\hat u_{k,t})$, with later actions given by the concatenated local policy means $\hat u_{k,t}=\mu_\theta(\hat x_{k,t})$ for $t>0$.
To account for completion or failure during prediction, define $z_{k,0}=1$ and $z_{k,t+1}=z_{k,t}c_k(\hat x_{k,t},\hat u_{k,t})$, giving the return estimate for an integer horizon $H\geq1$:
\begin{equation}
 \begin{aligned}
 M_k(x,u)={}&\sum_{t=0}^{H-1}\gamma^t z_{k,t}\hat r_k(\hat x_{k,t},\hat u_{k,t})\\
 &+\gamma^H z_{k,H}\bar Q\!\left(\hat x_{k,H},\mu_\theta(\hat x_{k,H})\right).
 \end{aligned}
 \label{eq:model-return}
\end{equation}
The first term accumulates predicted rewards, weighted by the probability of continuing, while the terminal critic estimates the return beyond the rollout.
Because later actions use deterministic policy means, the prediction introduces no additional entropy terms, leaving exploration to the reference objective.
During actor differentiation, model and critic parameters are fixed while derivatives through their inputs remain active, so the update follows predicted motion without differentiating the physical safety filter or whole-body controller.

\subsection{Per-robot gradient filtering}
A model gradient indicates how to raise predicted return, and its agreement with the critic gradient, which is learned from interaction data, is checked separately for each robot.
For robot $i$, let $g_k^i$ be the gradient from model $k$, with ensemble mean $\bar g^i$ and reference direction $q^i$ defined by
\begin{equation}
 g_k^i=\nabla_{u^i}M_k,\qquad
 \bar g^i=\frac{1}{K}\sum_k g_k^i,\qquad
 q^i=\nabla_{u^i}Q_\phi.
 \label{eq:gradients}
\end{equation}
We compare directions using cosine similarity $\cos_\epsilon$ with vector norms floored at $\epsilon>0$, truncate negative values with $\operatorname{sat}(z)=\min\{1,\max\{0,z\}\}$, and form the agreement scores
\begin{equation}
 \begin{aligned}
 e_i&=\min_k\operatorname{sat}\!\left(\cos_\epsilon(g_k^i,\bar g^i)\right),\\
 b_i&=\operatorname{sat}\!\left(\cos_\epsilon(\bar g^i,q^i)\right),\\
 A_{\mathrm E}&=\min_i e_i,\qquad
 A_{\mathrm{CA}}=\min_i(e_i b_i).
 \end{aligned}
 \label{eq:agreement}
\end{equation}
The score $e_i$ measures agreement across models, whereas $b_i$ compares their mean with the critic, making the minimum over robots sensitive to an opposed direction anywhere in the team.
For ensemble-gated (EG) guidance, we choose $A=A_{\mathrm E}$, while critic-anchored (CA) guidance uses $A=A_{\mathrm{CA}}$ to incorporate the reference direction.

To account for prediction spread as well as direction, let $v(x,u)$ be the ensemble variance of normalized one-step observation and reward predictions, and let $v_{\mathrm{cal}}>0$ be a reference scale obtained from a calibration quantile.
With variance multiplier $c_v>0$, these quantities define the guidance weight, which is held constant when differentiating the actor objective:
\begin{equation}
 w=\operatorname{sg}\!\left\{A\operatorname{sat}\!\left(1-\frac{v(x,u)}{c_vv_{\mathrm{cal}}}\right)\right\}.
 \label{eq:weight}
\end{equation}

\begin{figure*}[t]
\centering
\includegraphics[width=\textwidth]{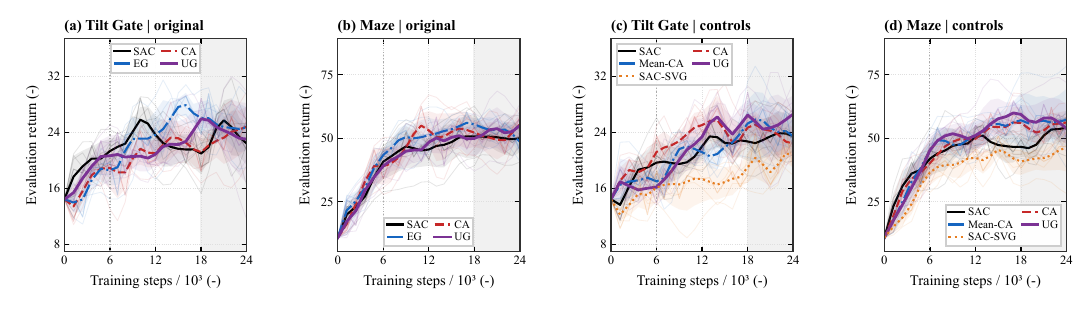}
\caption{Learning curves compare baselines in (a, b) and matched controls in (c, d), using common scales within each scene, with means shown as dark curves, individual runs faintly, and uncertainty shaded.}
\label{fig:learning}
\end{figure*}

The stop-gradient operation $\operatorname{sg}$ produces one scalar weight for the joint correction, which CA sets to zero if any robot has an opposed direction, while ungated (UG) guidance uses $w=1$.
Writing $\bar M=K^{-1}\sum_kM_k$, WMRG adds the difference between predicted and reference returns, weighted by $w$:
\begin{equation}
 J=J_{\mathrm{ref}}+\frac{\lambda}{H}\operatorname{E}_{R,\pi_\theta}
 \bigl\{w(x,u)\bigl(\bar M(x,u)-Q_\phi(x,u)\bigr)\bigr\}.
 \label{eq:objective}
\end{equation}
With correction strength $\lambda\geq0$, the expectation uses guidance samples $R$ from the reference batch, together with their sampled policy actions.
The reference objective uses every sampled state, guidance reuses its current actions, and zero weights leave reference learning active.
For robot $i$, the difference $\bar M-Q_\phi$ contributes action derivative $\bar g^i-q^i$, while the critics continue to learn from observed transitions.

When their current-action gradients are equal, that part of the correction vanishes, while later policy evaluations can still contribute through the rollout.
Detaching the weight keeps the selection criterion fixed during differentiation, so the actor follows the accepted return correction, instead of changing the gate to increase its own admission.

\subsection{From action agreement to policy updates}
For concatenated directions $q=(q^1,\ldots,q^m)$ and $\bar g=(\bar g^1,\ldots,\bar g^m)$, the joint inner product sums the individual contributions $q^{i\top}\bar g^i$, so positive contributions can conceal an opposed robot.
To characterize agreement independently of how these contributions are scaled, let $S=\operatorname{diag}(s_iI_{d_u})$ with $s_i>0$, where $I_{d_u}$ is the identity matrix:
\begin{equation}
 \begin{aligned}
 q^\top S\bar g\geq0\quad&\text{for all }s_i>0\\
 &\Longleftrightarrow\quad q^{i\top}\bar g^i\geq0\quad\forall i.
 \end{aligned}
 \label{eq:block-cone}
\end{equation}
A joint comparison tests $S=I$, whereas per-robot agreement preserves the sign under every positive rescaling, as proved in Appendix~\ref{app:gradient-details}.

Policy parameters affect the current action and later policy calls, so both derivative routes enter the correction, including propagation through predicted transitions.
Write the reparameterized current action as $u_\theta(x,\xi)$, where $\xi$ is parameter-independent policy noise, and define its Jacobian $L_\theta=\partial u_\theta/\partial\theta$.
Making the policy dependence of the predicted return explicit as $\bar M_\theta(x,u)$, define $f_\theta=\left.\partial_\theta\bar M_\theta(x,u)\right|_{u\,\mathrm{fixed}}$, which collects dependence through later policy calls while holding the current action fixed.
With the models and critics fixed, and the weight detached as in~\eqref{eq:weight}, the complete correction derivative is
\begin{equation}
 \begin{aligned}
 \nabla_\theta(J-J_{\mathrm{ref}})
 =\frac{\lambda}{H}\operatorname{E}_{R,\xi}
 \left\{w\left(L_\theta^\top(\bar g-q)+f_\theta\right)\right\}.
 \end{aligned}
 \label{eq:paths}
\end{equation}
The first term passes through the current action, whereas the second differentiates later policy calls, with each retaining subsequent propagation through the rollout.
Although the per-robot check constrains action directions, the policy Jacobian maps those directions into parameter space, where the full correction also includes $f_\theta$.

To isolate how filtering selects states, evaluate all corrections at a fixed policy and common states $x_s$, with current actions $u_s=\mu_\theta(x_s)$.
Define $c_s=(\lambda/H)\nabla_\theta(\bar M_s-Q_s)$ using both derivative routes, where $\bar M_s=\bar M_\theta(x_s,u_s)$ and $Q_s=Q_\phi(x_s,u_s)$, and let $w_s=w(x_s,u_s)$.
With $\operatorname{E}_s$ averaging these states, $\bar w=\operatorname{E}_sw_s$ and $G_1=\operatorname{E}_sc_s$, the weighted correction satisfies
\begin{equation}
 G_w=\operatorname{E}_s(w_sc_s)
 =\bar wG_1+\operatorname{E}_s\bigl\{(w_s-\bar w)c_s\bigr\}.
 \label{eq:gradient-budget}
\end{equation}
A constant weight produces $\bar wG_1$, while the remaining term depends on state selection, which can change the correction direction.

\begin{figure*}[t]
\centering
\includegraphics[width=\textwidth]{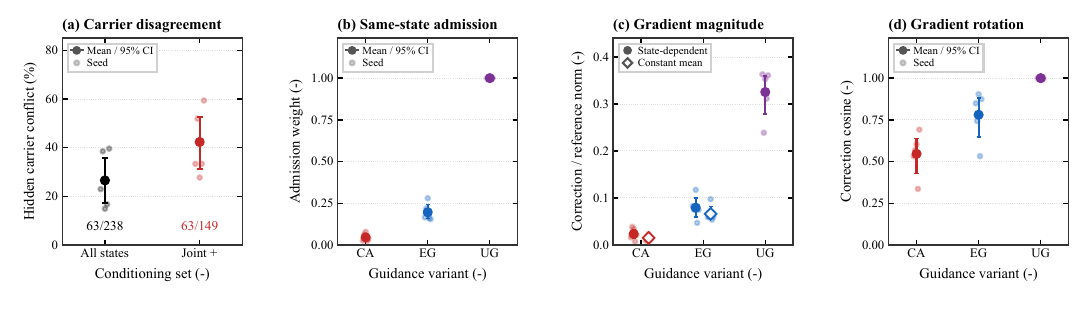}
\caption{At fixed policies and states, (a) reports per-robot conflicts with Joint + denoting positive joint agreement, (b) shows weights, and (c, d) compare correction magnitude and direction against equal-mean constant weights, with error bars indicating uncertainty.}
\label{fig:mechanism}
\end{figure*}

\begin{figure*}[t]
\centering
\includegraphics[width=\textwidth]{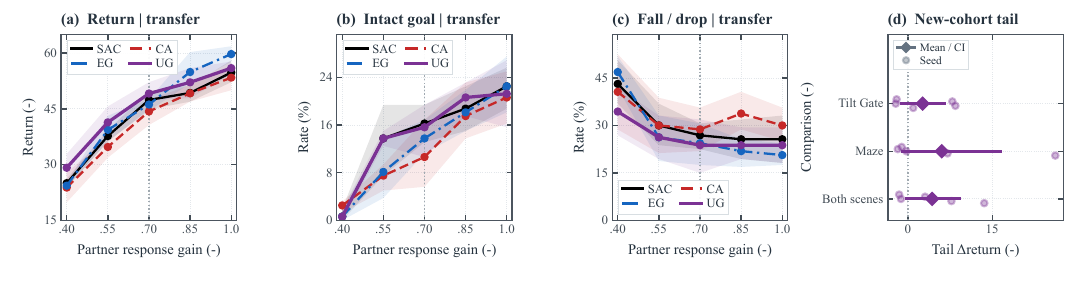}
\caption{Without retraining, panels (a--c) evaluate partner-response variation, with dotted lines marking training conditions. After independent retraining, (d) reports the UG--SAC mean-return difference over the final training period, with error bars indicating uncertainty.}
\label{fig:transfer}
\end{figure*}

\begin{figure*}[t]
\centering
\begin{minipage}[t]{0.485\textwidth}
\centering
\includegraphics[width=\linewidth]{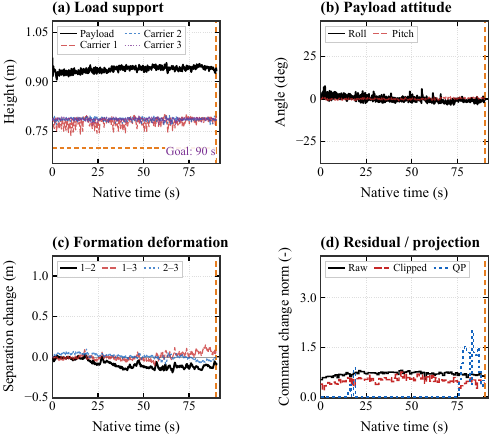}
\end{minipage}\hfill
\begin{minipage}[t]{0.485\textwidth}
\centering
\includegraphics[width=\linewidth]{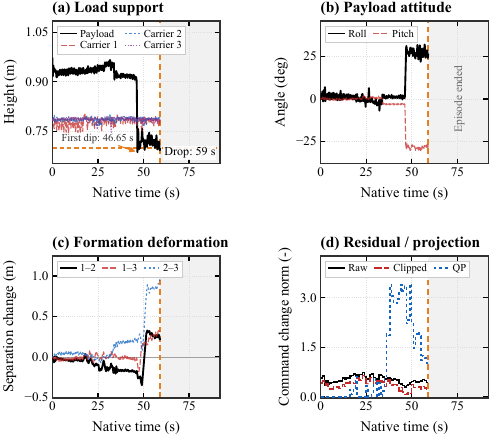}
\end{minipage}
\caption{From the same dining-room configuration, UG completes transport at left and SAC loses the payload at right, with shared scales for support height, payload attitude, robot separation, and commands, and gray shading after termination.}
\label{fig:dynamics}
\end{figure*}

\begin{figure*}[t]
\centering
\includegraphics[width=\textwidth]{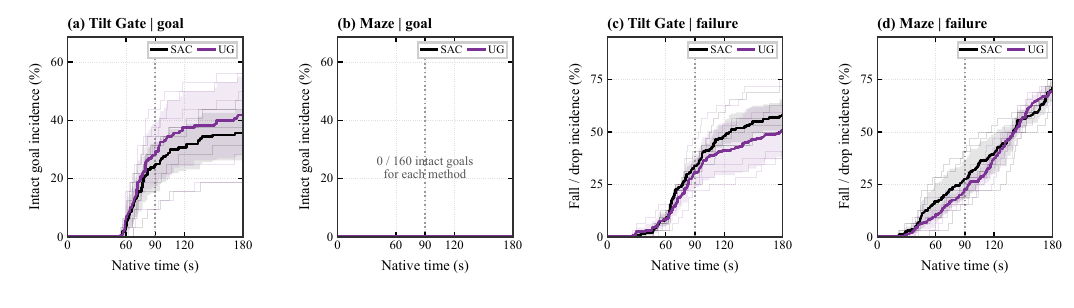}
\caption{Over extended execution in Tilt Gate and Maze, cumulative goal and failure curves distinguish delayed completion from later support loss, with dotted lines marking standard horizons and shading indicating uncertainty.}
\label{fig:horizon}
\end{figure*}

\begin{figure*}[t]
\centering
\includegraphics[width=\textwidth]{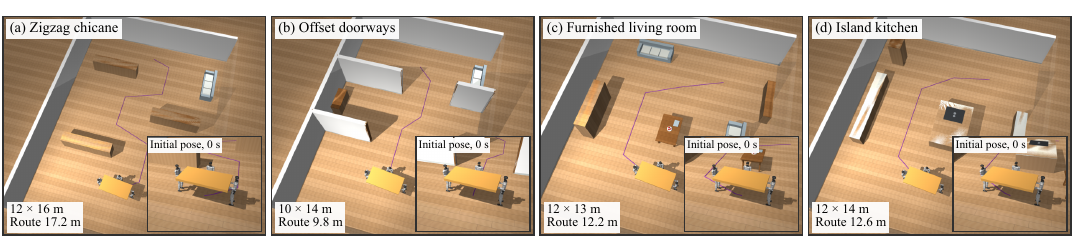}
\caption{The additional layouts impose distinct clearance and turning requirements, using alternating obstacles, offset doorways, living-room furniture, and a kitchen island. Purple curves indicate nominal routes, the rendered configurations show initial team poses, and each scene constrains the motion of both the robots and the payload.}
\label{fig:newlayouts}
\end{figure*}

\begin{figure*}[t]
\centering
\includegraphics[width=\textwidth]{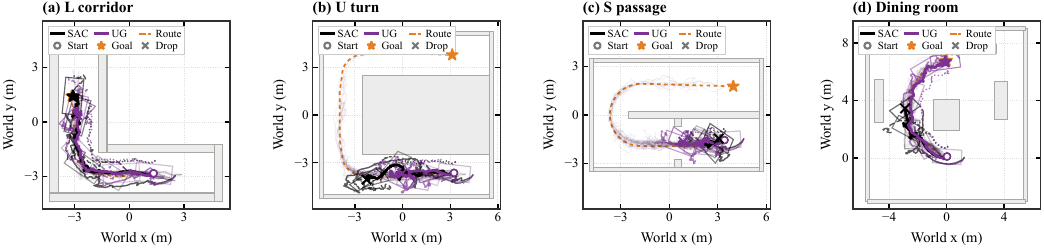}
\par\vspace{8pt}
\includegraphics[width=\textwidth]{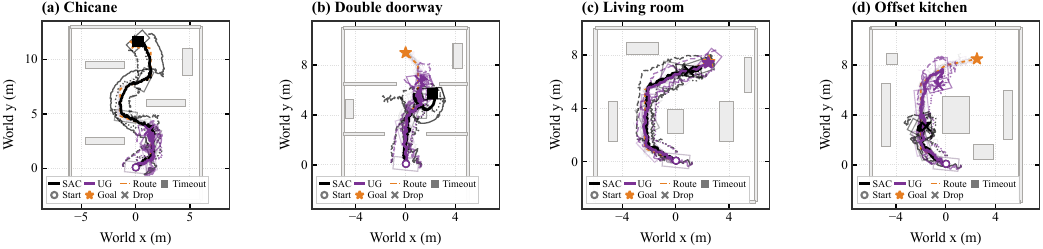}
\caption{In the upper row, paired passage and dining-room trajectories share initial conditions, with faint traces retaining repeated executions, line styles identifying robots, payload outlines showing orientation, and orange dashed lines marking nominal routes. In the lower row, the additional layouts vary obstacle spacing and turning room, with endpoint markers distinguishing arrival, physical failure, and time limits.}
\label{fig:trajectories}
\end{figure*}

\section{Results and discussion}
\label{sec:results}

\subsection{Experimental setup}
\label{sec:setup}
In MuJoCo~\cite{mujoco}, three Unitree G1 humanoid robots carry a rigid board, with two learning residual commands for planar velocity and yaw and the third following a fixed policy. Across methods, the nominal and whole-body controllers remain fixed, with the same safety filter implemented as a quadratic program (QP) and the same environment interaction budget. Tilt Gate requires passage through a narrow opening, whereas Maze requires successive turns around obstacles, exposing the policies to different demands on formation and turning. The common reward combines route progress with collision and payload-stability terms, alongside a task-completion reward, to evaluate the team throughout transport.

SAC provides the model-free reference, while the SAC--SVG adaptation uses the same ensemble architecture and fitting budget as WMRG, allowing a comparison of how model predictions enter policy learning. With three ensemble members, both methods predict three decision steps, while WMRG guides half a batch on alternate updates and SAC--SVG evaluates the full batch on every eligible update. To isolate selection between states, Mean-CA replaces each state's weight with the current minibatch mean, preserving the batch-average CA weight within that update.

We measure cumulative return, intact-goal rate, and fall/drop rate, where an intact goal denotes arrival without a robot fall or payload loss. Without retraining the policies, we vary partner response and test unseen layouts, using complete trajectories to examine the accompanying formation and payload motion. For gradient diagnostics, we fix policies and states, then compare state-dependent weights with equal-mean constants to isolate their effect.

\subsection{Learning with fewer model predictions}
\label{sec:learning}
Under equal environment interaction budgets, UG improves mean return over the SAC--SVG adaptation by approximately $11\%$, while lowering the fall/drop rate by $7.5$ percentage points (Table~\ref{tab:controls}). Counting each prediction step for each ensemble member, UG uses $75\%$ fewer model predictions, showing that the residual correction extracts useful learning information from a smaller prediction budget under this training schedule.

\begin{table}[t]
\caption{With equal environment interaction budgets, the methods are evaluated from common initial conditions, weighting both scenes equally in the reported results.}
\label{tab:controls}
\centering\small
\setlength{\tabcolsep}{3.5pt}
\begin{tabular}{lrrr}
\toprule
Method & Return & Intact goal (\%) & Fall/drop (\%) \\
\midrule
SAC & 39.2 & 10.0 & 37.5 \\
SAC--SVG & 36.9 & 6.25 & 41.6 \\
WMRG-UG & 40.8 & 11.6 & 34.1 \\
Mean-CA & 42.0 & 12.2 & 33.4 \\
WMRG-CA & 42.7 & 11.3 & 36.3 \\
\bottomrule
\end{tabular}
\end{table}

In the learning curves, UG and EG sustain higher late-training return than SAC, consistent with useful model guidance (Fig.~\ref{fig:learning}). In the matched comparison, CA attains the highest mean return, whereas Mean-CA attains the highest intact-goal rate and the lowest fall/drop rate.

\subsection{Per-robot filtering changes the correction direction}
\label{sec:admission-results}
Among states with positive joint model--critic gradient agreement, $42.3\%$ contain at least one robot whose corresponding gradients oppose each other, directly exposing the cancellation described by Eq.~\eqref{eq:block-cone} (Fig.~\ref{fig:mechanism}(a)). The joint sum can therefore be favorable, despite an opposed contribution from one robot, motivating the per-robot comparison.

At fixed policies and states, the correction directions have cosine similarities of $0.78$ for EG and $0.546$ for CA relative to their equal-mean constant-weight controls, establishing that filtering changes direction as well as magnitude. Under Eq.~\eqref{eq:gradient-budget}, different state weights change the relative contributions of their gradients, yielding a correction that uniform scaling cannot reproduce. On common held-out data, the variants have similar prediction errors but different weights and correction directions, showing that directional agreement supplies complementary information.

Because later predicted actions use the same policy parameters as the current action, they also contribute to the update, as expressed by Eq.~\eqref{eq:paths}. Across variants, the mean ratio of the later-policy contribution's norm to the current-action contribution's norm exceeds one, reaching $2.49$ for CA. These measurements establish the importance of later policy calls, complement the current-action agreement tests, and support retaining both derivative routes.

\subsection{Coordinated transport under changing task conditions}
\label{sec:transfer-results}
Without retraining, UG retains higher mean return than SAC throughout the tested partner-response range, with an aggregate improvement of $6.34\%$ (Fig.~\ref{fig:transfer}). Because the two methods attain the same aggregate intact-goal rate, the return improvement concerns transport along the route, as distinct from completing more episodes. Unseen layouts change clearance and turning requirements, altering the relative positions needed for transport, as examined in Appendix~\ref{app:transfer}.

In the paired dining-room example, UG maintains consistent robot separation during turning, with the payload remaining supported until arrival (Fig.~\ref{fig:dynamics}). In the corresponding SAC trajectory, increasing separation accompanies growing payload tilt, followed by payload loss. Together, the paths and motion traces relate the paired outcomes to formation and payload support, connecting learned corrections to transport behavior.

\section{Conclusions}
World-model residual guidance learns coordinated corrections above an existing control hierarchy, using short predictions to supplement interaction-based learning, while retaining local policies for execution.
\begin{itemize}
\item By checking agreement for each robot, the filtering rule retains distinctions that disappear under aggregation, while the derivative decomposition traces the resulting correction through policy learning.
\item Against SAC--SVG with the same model architecture, ungated guidance improves mean return by approximately $11\%$, while using $75\%$ fewer model predictions under equal environment interaction budgets.
\item With mean weights matched, EG and CA produce correction-direction cosines of $0.78$ and $0.546$ relative to uniform weighting, demonstrating that state selection changes how the policy learns.
\end{itemize}

\appendices
\section{Gradient properties}
\label{app:gradient-details}

\subsection{Per-robot agreement and mixed directions}
Let $a_i=q^{i\top}\bar g^i$, so $q^\top S\bar g=\sum_i s_i a_i$, and first suppose every $a_i\geq0$.
Every positive choice of $s_i$ then preserves a nonnegative sum, whereas if some $a_j<0$, fixing the other scales and increasing $s_j$ makes that sum negative.
This proves~\eqref{eq:block-cone}, identifies agreement on each robot as the relevant condition, and explains why a single unweighted sum can conceal opposing contributions.

For a state with positive CA weight, every nonzero reference block satisfies $q^{i\top}\bar g^i>0$, so mixing the reference and model directions at the same current action gives
\begin{equation}
 q^{i\top}h^i=(1-\eta)\lVert q^i\rVert^2+\eta q^{i\top}\bar g^i>0,
 \label{eq:appendix-mixed}
\end{equation}
where $h=(1-\eta)q+\eta\bar g$, the mixing coefficient obeys $0\leq\eta\leq1$, and positivity follows from the two nonnegative contributions.
If the reference and correction average over $B$ and $n$ samples respectively, and both reuse the same current action, their critic-related action component has $\eta=(B/n)(\lambda/H)w$ on each selected sample.
This statement concerns the value-related action directions, with entropy and residual penalties handled separately, while the complete correction retains the later-policy derivative in~\eqref{eq:paths}.

\subsection{The policy mapping changes directional agreement}
A policy Jacobian changes the inner product between action directions, even when those directions agree, as the following single-robot construction demonstrates.
Take $q=(1,0)$ and $\bar g=(3,4)$ with $\epsilon<1$, let all model directions coincide with zero prediction variance, and obtain CA weight $w=0.6$.
With effective mixing coefficient $\eta=0.2$, the mixed direction is $h=(1.4,0.8)$, giving $q^\top h=1.4>0$.
Choose a policy Jacobian whose positive-definite product is
\begin{equation}
 L_\theta L_\theta^\top=
 \begin{pmatrix}1&-2\\-2&5\end{pmatrix}\succ0,
 \label{eq:appendix-parameter-metric}
\end{equation}
which defines a valid local mapping, yields the parameter-space inner product below, and reverses the action-space sign:
\begin{equation}
 (L_\theta^\top q)^\top(L_\theta^\top h)
 =q^\top L_\theta L_\theta^\top h=-0.2.
 \label{eq:appendix-alignment-reversal}
\end{equation}

\subsection{State selection at a matched mean weight}
With the models, critics, and policy fixed, the mean-weight control evaluates the same current actions and states but replaces every $w_s$ by $\bar w$, giving the correction $\bar wG_1$.
Since $\operatorname{E}_s(w_s-\bar w)=0$, subtracting the constant vector $G_1$ inside the remaining expectation leaves it unchanged, yielding
\begin{equation}
 G_w-\bar wG_1
 =\operatorname{E}_s\bigl\{(w_s-\bar w)(c_s-G_1)\bigr\}.
 \label{eq:appendix-centered-selection}
\end{equation}
The residual term therefore depends on the association between state weights and correction vectors, vanishes when either is constant across the evaluated states, and can be nonzero even when the average weight is matched.
Because each $c_s$ contains both derivative routes in~\eqref{eq:paths}, this identity applies to the complete model correction, including the contribution from later policy calls.

\section{Transport across layouts and execution horizons}
\label{app:transfer}

Extending execution separates slow completion from later support loss, with cumulative curves retaining every episode, as shown in Fig.~\ref{fig:horizon}.
In Tilt Gate, additional arrivals accumulate beyond the standard horizon, whereas Maze records later failures without intact arrivals in the evaluated runs.
These outcomes complement cumulative return, distinguish route progress from sustained support through arrival, and explain why both goal and failure curves are considered.

Across the unseen layouts, clearance and turning requirements shape the required formation, with the layouts shown in Fig.~\ref{fig:newlayouts} and paired trajectories in Fig.~\ref{fig:trajectories}.

\end{document}